\documentclass[letterpaper]{article} 
\usepackage{aaai2027}  
\usepackage[hyphens]{url}  
\usepackage{graphicx} 
\usepackage{natbib}  
\usepackage{caption} 
\usepackage{algorithm}
\usepackage{algorithmic}
\usepackage{microtype}
\usepackage{graphicx}
\usepackage{subcaption}
\usepackage{booktabs} 
\usepackage{xcolor}
\usepackage{colortbl}
\usepackage{arydshln} 
\usepackage{multirow}
\definecolor{BestBG}{HTML}{F4B8B8}    
\definecolor{SecondBG}{HTML}{EDE7F6}  
\definecolor{MyRed}{HTML}{F4B8B8}    
\definecolor{MyBlue}{HTML}{EDE7F6}   
\newcommand{\best}[1]{\cellcolor{BestBG}\textbf{#1}}      
\usepackage{multirow}
 \usepackage{amsmath}
\usepackage{amssymb}
\usepackage{mathtools}
\usepackage{amsthm}
\usepackage{float}
\usepackage[capitalize,noabbrev]{cleveref}
\usepackage{newfloat}
\usepackage{listings}
\DeclareCaptionStyle{ruled}{labelfont=normalfont,labelsep=colon,strut=off} 
\floatstyle{ruled}
\newfloat{listing}{tb}{lst}{}
\floatname{listing}{Listing}

\usepackage{booktabs}

\title{Consistent Multi-Image Multi-Turn Editing with Memory-Conditioned Fusion}
\author{
    Xingyuan Li\textsuperscript{\rm 1},
    Kehan Li\textsuperscript{\rm 2},
    Yu Lu\textsuperscript{\rm 1},
    Yawei Luo\textsuperscript{\rm 2},
    Lunxi Yuan\textsuperscript{\rm 3},
    Yi Yang\textsuperscript{\rm 1}\corresponding
}

\affiliations{
    \textsuperscript{\rm 1}ReLER, College of Artificial Intelligence, Zhejiang University\\
    \textsuperscript{\rm 2}School of Software Technology, Zhejiang University\\
    \textsuperscript{\rm 3}OPPO AI Center, Guangdong OPPO Mobile Telecommunications Corp., Ltd.\\
    yangyics@zju.edu.cn
}

\begin{document}

\maketitle

\begin{figure*}[t]
\centering
\includegraphics[width=0.98\textwidth]{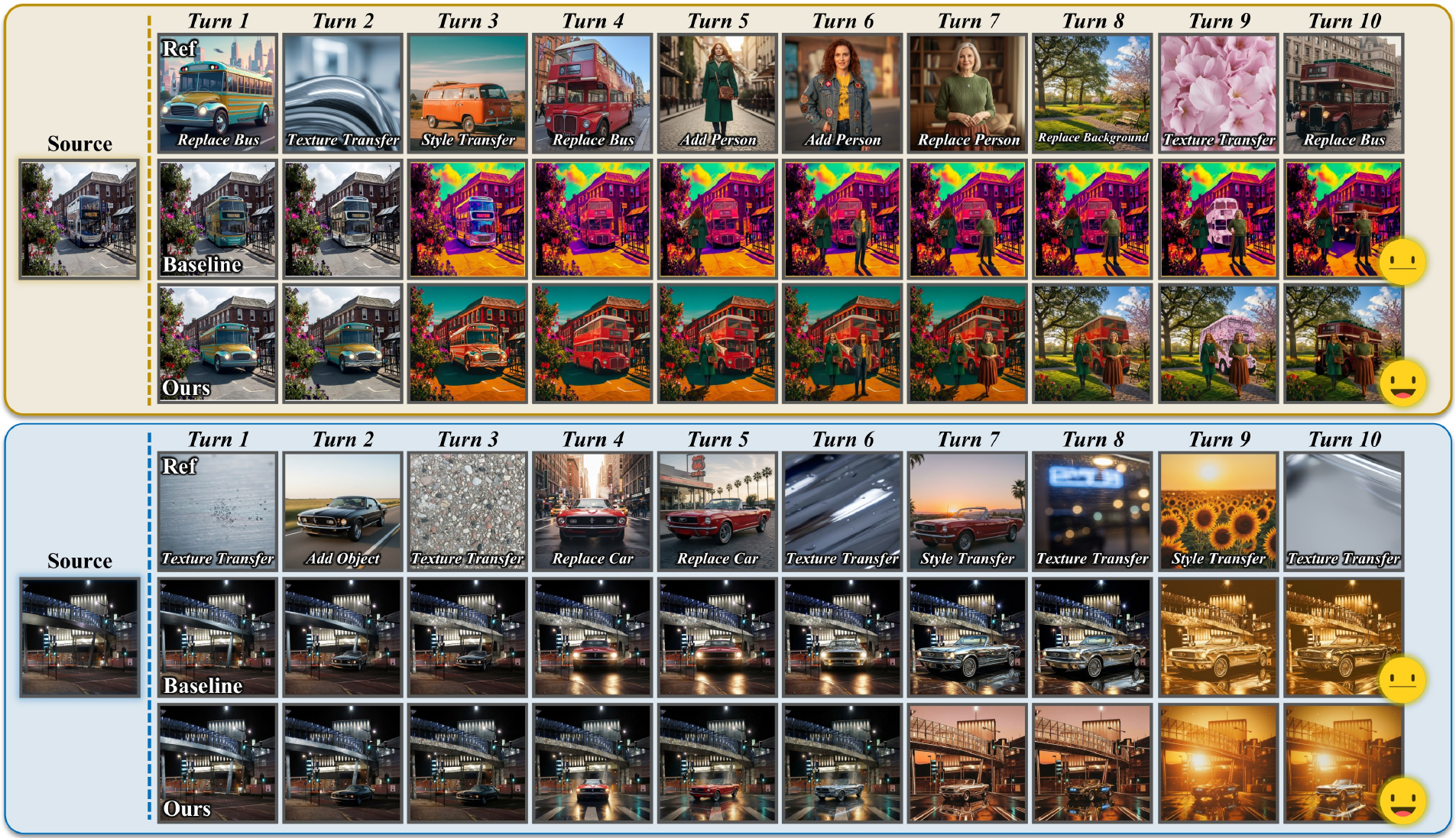}
\caption{Multi-turn image editing with multiple reference images. At each turn, the model receives a new reference image and an editing instruction. Without multi-turn framework and long-term memory, the baseline gradually accumulates errors and fails to preserve attributes introduced in earlier turns. In contrast, our method maintains stable appearance and semantic consistency over long editing trajectories by selectively preserving and reusing historical editing information with our cross-turn visual memory mechanism.}
\label{fig:new_first_figure}
\end{figure*}

\begin{abstract}
Recent diffusion-based image editing models have demonstrated strong capabilities in instruction-driven visual manipulation. However, existing methods still struggle in realistic workflows that involve multiple reference images and extended multi-turn edits: they often fail to disentangle visual information across references and suffer from identity drift and quality degradation as edits accumulate. To address these limitations, we first construct a dedicated multi-turn multi-image dataset consisting of chained editing trajectories, where each turn includes a source image, a reference image, and a textual instruction, and the output is fed into the next turn. Built upon this data foundation, we develop a 
\textbf{Multi-Turn Image Editing Framework} that enables diffusion-based editors to learn progressive refinement and long-horizon consistency from sequential supervision. To further preserve consistency across iterative edits, we incorporate a 
\textbf{Cross-Turn Visual Memory Mechanism}
that selectively retrieves relevant information from previous turns and conditions it into the current editing process. Extensive experiments demonstrate that our method achieves state-of-the-art performance.
\end{abstract}


\section{Introduction}

In recent years, diffusion-based image editing has achieved remarkable progress, enabling users to modify visual content through natural language instructions with high fidelity and flexibility. Trained on large-scale text–image datasets, these models demonstrate strong capabilities in semantic alignment, localized modification, and overall visual coherence.  Early research in this area has primarily focused on the single-turn editing setting, where a single instruction is performed to an input image to produce an edited output. Previous approaches have achieved stable and competitive performance in tasks such as attribute modification, object insertion, and style transfer, laying a solid foundation for modern instruction-driven image editing.

However, in real-world scenarios, users typically refine images through multi-turn interactions, where each instruction builds upon the results of previous edits. Such multi-turn workflows are common in applications such as portrait retouching, product image editing, and creative content production, where achieving the desired result requires iterative adjustments rather than a single one-shot edit. Meanwhile, complex editing requests often rely on multiple reference images to specify constraints such as appearance, style, and identity. Consequently, practical image editing naturally calls for a multi-image input and multi-turn paradigm.
From a modeling perspective, incorporating multiple reference images is essentially a form of long-context visual conditioning, where relevant visual information must be retained, accessed, and integrated over extended input contexts. Under this setting, a model must accurately interpret and fuse visual cues from multiple reference images within each turn. More importantly, it must preserve semantic consistency and visual stability across successive turns, enabling edits to be accumulated in a reliable and coherent manner.

Existing image editing methods~\cite{xia2025dreamomni2, wu2025omnigen2, seedream2025seedream, qu2025vincie} have shown strong capability in handling complex visual conditions, including multiple reference images. However, they still struggle to support multi-turn interactive editing, where edits must be accumulated and preserved across successive iterations. Most existing approaches treat multi-turn editing as a naive extension of single-step editing, simply reusing the most recent output as input, without explicitly modeling long-term editing states or cross-turn dependencies. Consequently, over successive editing steps, models often exhibit unstable visual quality and fail to consistently preserve visual attributes introduced in earlier turns. This degradation arises from cumulative errors introduced at each editing step, including lossy VAE encoding and decoding across turns and compounding artifacts in the latent space, which progressively erode visual fidelity over long editing sequences. Moreover, coherent image–text training data across multiple editing turns remains scarce, further exacerbating this issue. As illustrated in Figure \ref{fig:new_first_figure}, without an explicit memory mechanism, the baseline progressively loses visual consistency across turns, whereas our method maintains stable appearance throughout the entire editing sequence.

While prior explanations attribute this degradation to cumulative errors introduced at each editing step, such as lossy VAE encoding and compounding latent artifacts, these factors alone do not fully explain the persistent loss of long-term consistency.
We argue that these limitations primarily stem from the absence of an explicit long-term editing memory mechanism. Without a principled way to selectively preserve and reuse information from previous turns, models inevitably suffer from 
accumulated visual fidelity degradation and semantic drift, undermining the stability and reliability of multi-turn image editing even when strong multi-image conditioning is available.

Motivated by these observations, we propose a 
Multi-Turn Image Editing Framework
that explicitly models both cross-image structure and cross-turn dependencies. Specifically, we first construct a dedicated multi-image multi-turn image editing dataset, consisting of chained editing trajectories with 3 to 10 consecutive turns. Each turn includes a source image, a reference image, and a textual instruction, where the output of one turn is used as the input to the next. This trajectory-based formulation enables the model to learn progressive, cumulative refinements while preserving semantic coherence across extended editing sequences.

Building upon this dataset, we develop a unified editing architecture.
To address the fundamental challenge of maintaining long-horizon consistency, we introduce a Cross-Turn Visual Memory Mechanism that maintains a compact yet semantically rich representation of historical editing states. Rather than relying solely on the immediate previous output, the framework selectively retrieves and integrates relevant visual context from prior turns based on the current instruction and intermediate image, enabling the model to coherently accumulate edits while preserving subject identity and visual attributes across arbitrarily long editing sequences.
Our contributions can be summarized as follows:
\begin{itemize}
    \item We propose a novel multi-image input and multi-turn image editing framework built upon an open-source foundation image editing model, which explicitly addresses visual disambiguation and long-term consistency challenges in multi-turn editing.
    \item We construct a dedicated multi-turn multi-image editing dataset with chained sequences of 3–10 turns, enabling models to learn progressive, identity-preserving refinements over multiple steps. 
    \item We introduce a Cross-Turn Visual Memory Mechanism that retrieves relevant historical visual memories per turn to maintain subject identity and prevent quality drift in extended multi-turn editing. 
\end{itemize}

\section{Related Works}

\begin{figure*}[htbp]  
\centering  
\includegraphics[width=\textwidth]{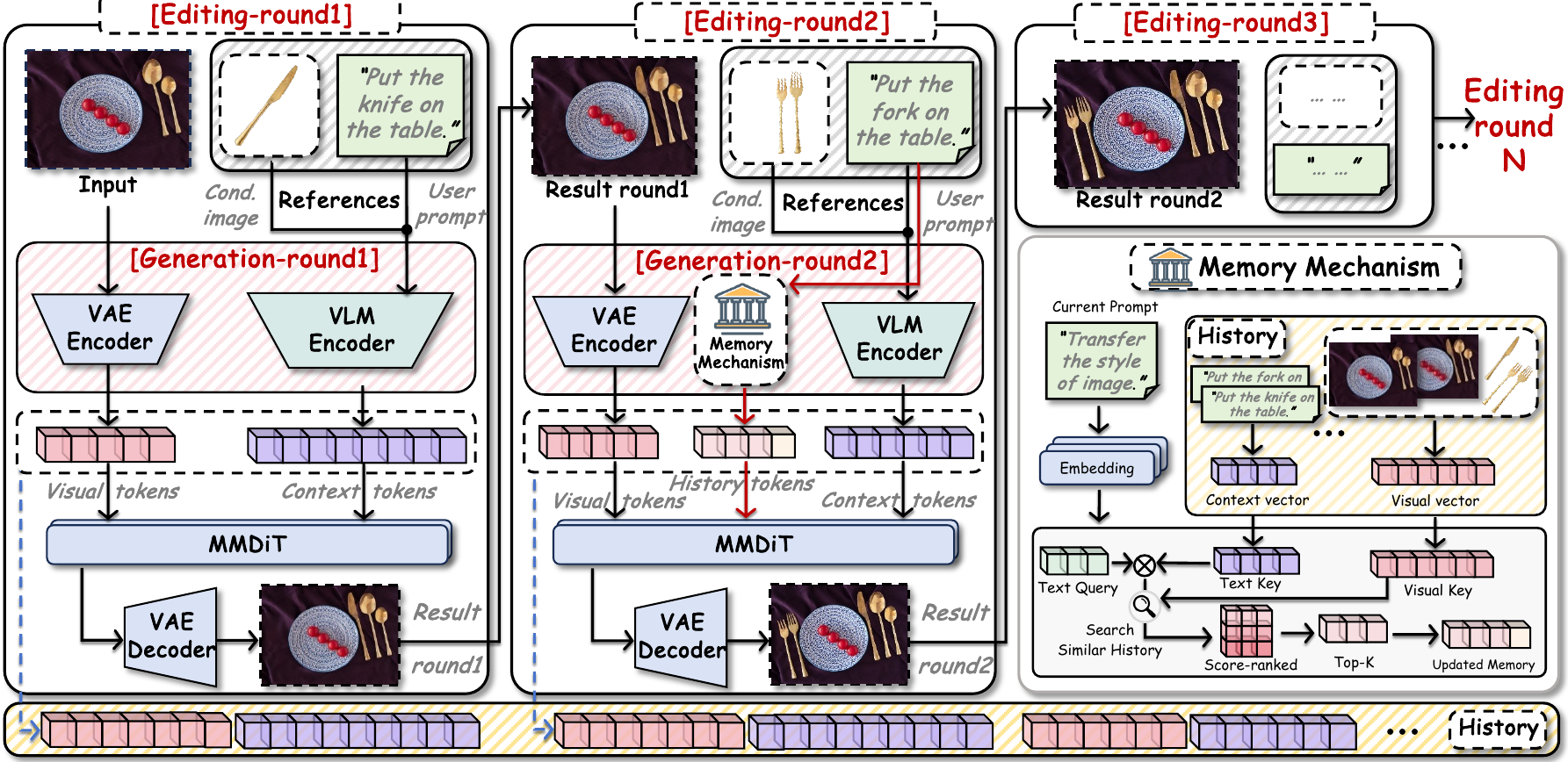}
\caption{Overview of the proposed multi-turn image editing pipeline with the Cross-Turn Visual Memory Mechanism. At each turn, the model takes the current image, reference images, and an editing instruction as input and generates an updated result using a diffusion transformer. Historical visual context from previous turns is stored in memory and queried by the current instruction, and the retrieved information is injected into denoising for consistent edit accumulation across turns.}  
\label{fig:pipeline}
\end{figure*}

\subsection{Image Editing}
Large-scale diffusion models~\cite{podell2023sdxl, rombach2022high} have greatly advanced image editing. Early methods, such as Prompt-to-Prompt~\cite{hertz2022prompt}, introduced cross-attention control, with later structure-aware or training-free extensions including Plug-and-Play~\cite{tumanyan2023plug} and MasaCtrl~\cite{cao2023masactrl}. Recent methods further combine language models with diffusion to refine editing instructions, such as MGIE~\cite{fu2023guiding} and SmartEdit~\cite{huang2024smartedit}.
A parallel line of work focuses on training or fine-tuning diffusion models to directly follow editing instructions. InstructPix2Pix~\cite{brooks2023instructpix2pix} first demonstrates flexible instruction-conditioned editing, while InstructDiffusion~\cite{geng2024instructdiffusion}, UltraEdit~\cite{zhao2024ultraedit}, and OmniEdit~\cite{wei2024omniedit} scale instruction-based editing via large datasets and multi-task training.

\subsection{Information Fusion}
Diffusion-based fusion methods often rely on text-guided generation~\cite{rombach2022high, li2022mat, lugmayr2022repaint}, but provide limited control over object appearance. Blended Diffusion~\cite{avrahami2022blended}, Talk2Image~\cite{ma2025talk2image}, and ReasonEdit~\cite{yin2025reasonedit} improve controllability or multi-turn consistency through localized conditioning, structured prompts, or reasoning. Image-guided fusion methods~\cite{gafni2020wish, brown2022end, li2023gligen, yang2023paint,lu2024exploiting,zhou2026bidedpo}, such as TF-ICON~\cite{lu2023tf}, DreamFuse~\cite{huang2025dreamfuse}, and FreqEdit~\cite{liao2025freqedit}, further incorporate reference images or historical details to enhance controllability and reduce appearance drift.

\section{Data Collection}

To support multi-turn image editing with multiple reference images, we construct a trajectory-based dataset that explicitly models sequential editing processes. Each sample forms an editing trajectory, where the output of one turn serves as the input to the next, enabling the modeling of long-horizon dependencies. Editing instructions specify the changes at each turn, and reference images provide visual cues for the requested edits. 

\textbf{Dataset Overview.}
Our dataset contains 2,214 editing trajectories with 10,700 turns, where each trajectory consists of 3--10 sequential editing steps. The dataset covers both atomic editing trajectories and compositional editing trajectories, including style transfer, object addition, object replacement, texture modification, and background editing. 

\textbf{Data Source and Construction.}
The initial images are derived from COCO 2017~\cite{lin2015microsoft} and OpenImages~\cite{OpenImages}. We use Qwen2.5-VL-7B~\cite{bai2025qwen2} and Gemini-3-Flash-Preview to generate editing instructions, and employ Nano Banana Pro, Grounding DINO, SAM-2~\cite{ravi2024sam}, and LaMa to construct edited results and reference images. Owing to the strong editing capability of Nano Banana Pro, we empirically observe that its multi-turn editing results exhibit negligible quality degradation across successive turns, and therefore regard its outputs as high-quality pseudo-ground-truth annotations for training and evaluation.

\section{Method}

\subsection{Multi-Turn Image Editing Framework}

To accommodate users’ needs for continuous and iterative image editing, we propose a \emph{Multi-Turn Image Editing Framework} to support progressive image editing under multi-image inputs, as shown in Figure \ref{fig:pipeline}. In this framework, the user provides a sequence of editing instructions, and each editing turn may involve multiple reference images that specify appearance, style, identity, or structural constraints. Instead of treating each edit as an isolated operation, the framework explicitly models image editing as a multi-turn refinement process, where the output of the previous turn is used as the input to the next, thereby enabling fluent, consistent, and user-driven image editing throughout the entire interaction.

Formally, at the $k$-th turn, the model takes the current source image $\mathbf{I}_{k-1}$, the reference-image set $\mathcal{R}_k=\{\mathbf{R}_k^j\}_{j=1}^{N_k}$, the textual instruction $\mathbf{T}_k$, and the retrieved history tokens $\mathbf{H}_k$ as inputs, and produces the edited result $\mathbf{I}_k$:
\begin{equation}
\mathbf{I}_k =
\mathcal{F}_{\theta}
\left(
\mathbf{I}_{k-1},
\mathcal{R}_k,
\mathbf{T}_k,
\mathbf{H}_k
\right),
\quad k=1,2,\ldots,K,
\label{eq:multi_turn_editing}
\end{equation}
where F denotes the editing model and K is the total number of turns. This iterative formulation decomposes complex edits into simpler steps and reflects real-world interactive editing workflows.

A key challenge in multi-turn image editing is that attributes introduced in previous turns are only implicitly encoded in the latest edited image, rather than being retained as explicit editing constraints. Consequently, subsequent edits that rely solely on the current source image and reference images may overwrite or distort previously established attributes, leading to identity drift, visual inconsistency, and progressive quality degradation. To address this issue, we introduce a \emph{Cross-Turn Visual Memory Mechanism} that stores multimodal records of completed editing turns and retrieves historical information relevant to both the current instruction and the current visual state. The retrieved information is incorporated into the current editing process as history-conditioning tokens, allowing new modifications to build upon previously established visual states while reducing interference from irrelevant editing history.

\begin{figure*}[htbp]  
\centering  
\includegraphics[width=\textwidth]{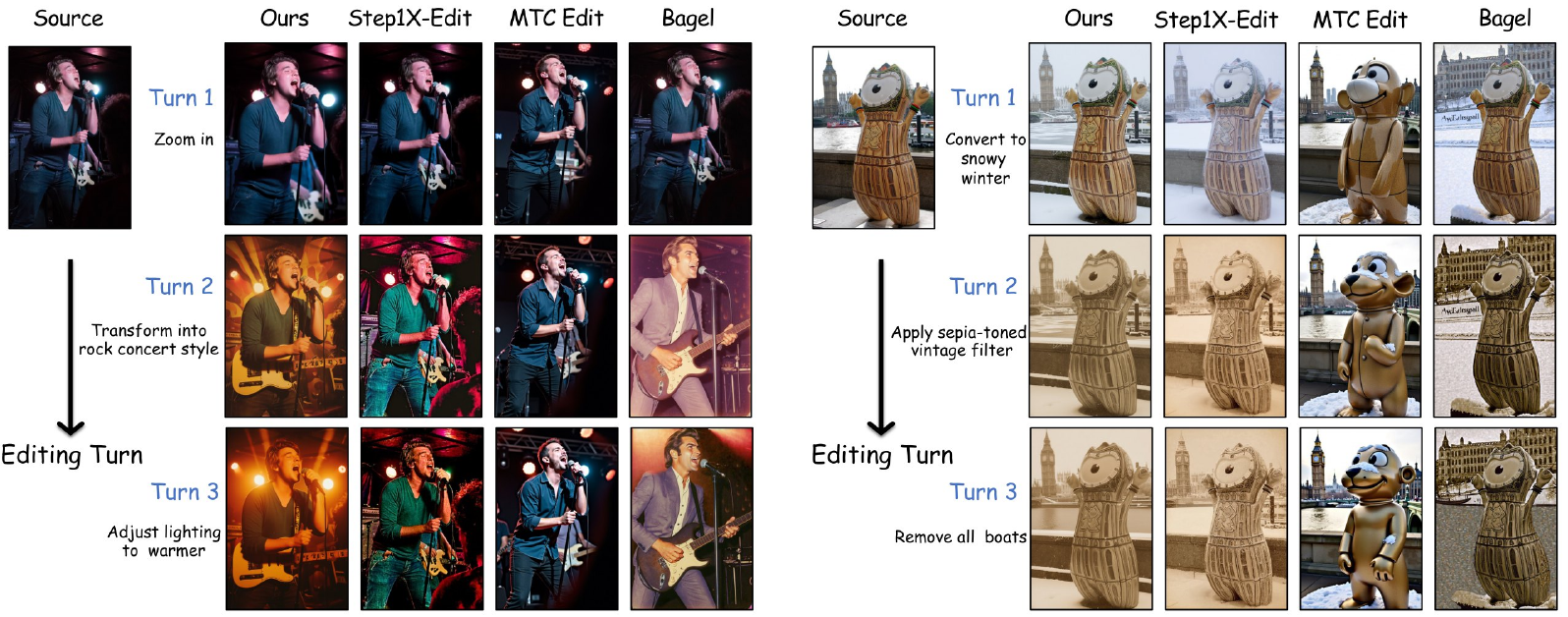}
\caption{Qualitative results on Pico-Banana for single-image multi-turn editing across three progressive editing turns. Comparison includes Step1X-Edit, Multi-turn Consistent Image Editing, Bagel, and our method.}  
\label{fig:Single-image Multi-turn}
\end{figure*}

\subsection{Cross-Turn Visual Memory Mechanism}

The Cross-Turn Visual Memory Mechanism introduces a persistent and diffusion-timestep-independent representation of historical context, enabling consistent editing behavior and preventing error accumulation in long-horizon editing sessions. Instead of propagating intermediate latents across turns~\cite{liao2025freqedit}, we encode historical information at the image–text level, yielding a reusable and semantically grounded representation of historical priors. 
Formally, for the $i$-th completed editing turn, we define a multimodal memory record:

\begin{equation}
\begin{aligned}
\mathbf{c}_i
&=
\operatorname{Pool}\!\left(
E_c(\mathbf{T}_i,\mathcal{R}_i)
\right),
\qquad
\mathbf{v}_i
=
\operatorname{Pool}\!\left(
E_v(\mathbf{I}_i)
\right),\\
\mathcal{M}_i
&=
(\mathbf{c}_i,\mathbf{v}_i),
\qquad
\mathcal{B}_{k-1}
=
\left\{\mathcal{M}_i\right\}_{i=1}^{k-1}.
\end{aligned}
\label{eq:memory_bank}
\end{equation}
where $E_c$ and $E_v$ denote the context and visual encoders, respectively, $\operatorname{Pool}(\cdot)$ denotes token pooling, and $\mathcal{B}_{k-1}$ is the memory bank before turn $k$.

Given the memory state $\mathcal{B}_{k-1}$, the objective is to extract a turn-specific summary aligned with the current editing intent and visual state. 
In practice, each memory record stores the multimodal context of one completed editing turn, including its edited result image, reference images, and editing instruction. The reference images and instruction are encoded into the context vector $\mathbf{c}_i$, while the edited result is encoded into the visual vector $\mathbf{v}_i$. Together, these representations allow the memory to capture both visual appearance and semantic editing intent across editing turns.

At the $k$-th turn, the current instruction and source image are jointly encoded into a multimodal query:
\[
\mathbf{q}_k
=
W_Q
\left[
E_t(\mathbf{T}_k);
\operatorname{Pool}\!\left(E_v(\mathbf{I}_{k-1})\right)
\right].
\]
This multimodal query allows the retrieval process to consider both the semantic intent of the current instruction and the visual content of the current source image.
Each memory record $\mathcal{M}_i\in\mathcal{B}_{k-1}$ is projected into a key and a value through $\psi_K(\cdot)$ and $\psi_V(\cdot)$, respectively. We select the $K_m$ records with the highest query--key similarities and denote their index set as $\mathcal{S}_k$. The normalized relevance weight of each selected record is defined as
\begin{equation}
w_{k,i}
=
\frac{
\exp\!\left(
\langle\mathbf{q}_k,\psi_K(\mathcal{M}_i)\rangle/\sqrt{d}
\right)
}{
\sum_{j\in\mathcal{S}_k}
\exp\!\left(
\langle\mathbf{q}_k,\psi_K(\mathcal{M}_j)\rangle/\sqrt{d}
\right)
},
\quad i\in\mathcal{S}_k .
\label{eq2}
\end{equation}

The retrieved memory and the corresponding history-conditioning tokens are computed as
\begin{equation}
\tilde{\mathbf{m}}_k
=
\sum_{i\in\mathcal{S}_k}
w_{k,i}\psi_V(\mathcal{M}_i),
\qquad
\mathbf{H}_k=P_H(\tilde{\mathbf{m}}_k).
\label{eq:memory_fusion}
\end{equation}


The retrieved memory state $\tilde{\mathbf{m}}_k$ is projected into history-conditioning tokens $\mathbf{H}_k$ and injected into the diffusion model together with the current visual and context tokens.
Specifically, the history-conditioning tokens are fused with the current textual and visual inputs before entering the denoising network, enabling joint inference across the current editing instruction, reference images, current source image, and historical editing context. In this formulation, the retrieved memory serves as an auxiliary historical condition, allowing the model to preserve previously introduced attributes while performing new edits.

To suppress irrelevant or noisy historical signals, the Top-$K_m$ selection defined in Eq.~(\ref{eq2}) first removes memory records with low joint relevance to the current instruction and source image. The normalized weights then determine the relative contribution of the selected records to the final memory representation. This retrieval mechanism allows the model to focus on relevant historical edits while reducing interference from unrelated past information, thereby improving long-term consistency and reducing identity drift across multi-turn editing sequences.

\begin{figure*}[!t]  
\centering  
\includegraphics[width=\textwidth]{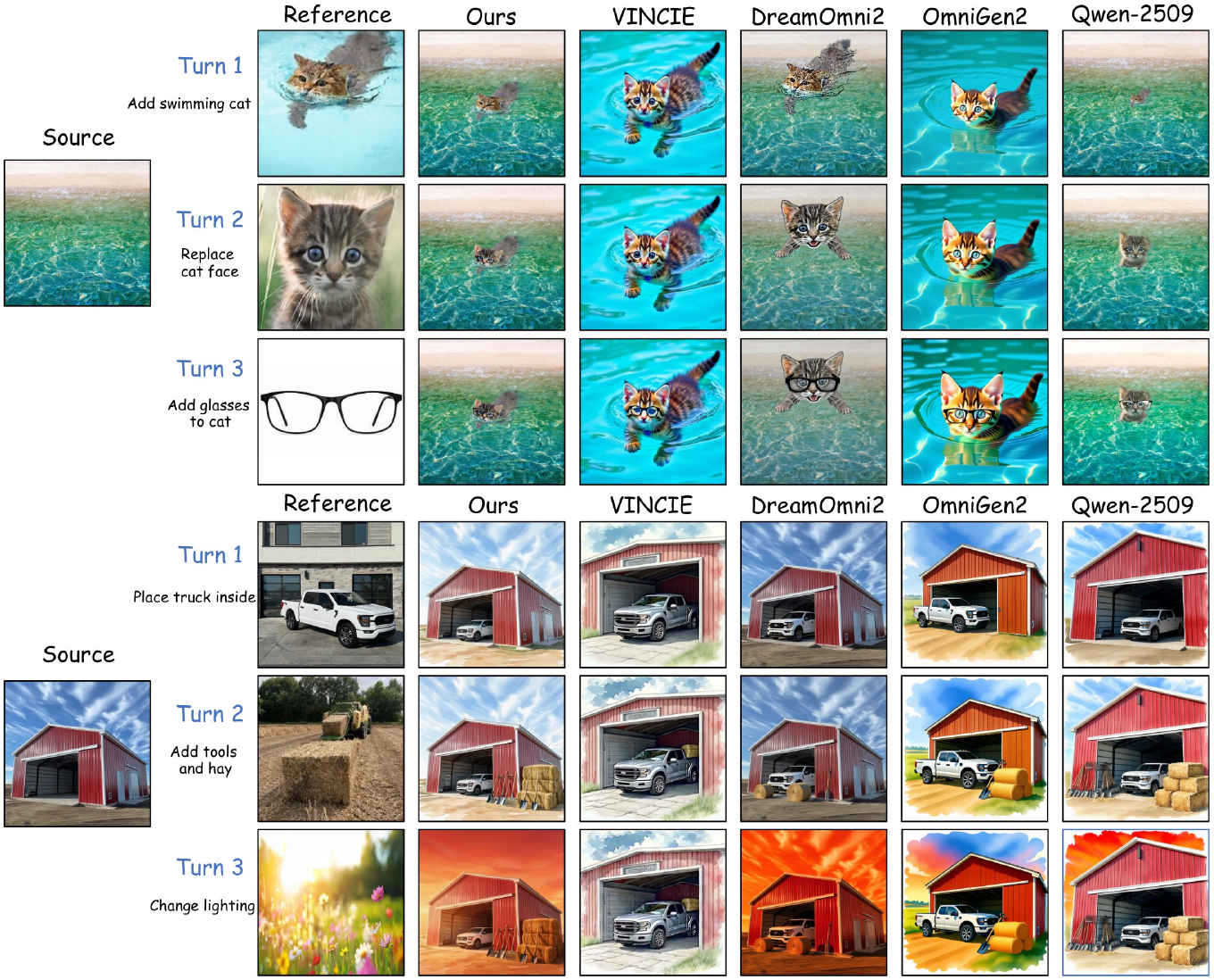}
\caption{Qualitative results on our dataset for multi-image input and multi-turn editing across three progressive editing turns. Comparison includes VINCIE, DreamOmni2, OmniGen2, Qwen-2509, and our method.}
\label{fig:Multi-image Multi-turn}
\end{figure*}

\subsection{Training Strategy}

\begin{table}[ht]
  \centering
   \caption{Quantitative results on Pico-Banana for single-image multi-turn editing. \textbf{Boldface} represents the best results.}
  \small
  \renewcommand\arraystretch{1.2} 
  \setlength{\tabcolsep}{2.8mm}
  
  \begin{tabular}{l|cccc}
    \hline
    \multirow{2}{*}{\textbf{Method}} & \multicolumn{4}{c}{\textbf{Metrics}} \\ 
    \cline{2-5}                           
    & CLIP-I$\uparrow$ & Clip-T$\uparrow$ & DINO$\uparrow$ & LPIPS$\downarrow$ \\
    \hline
    
    Bagel      & 0.794 & 0.746 & 0.611 & 0.532 \\
    MTC-Edit  & 0.790 & 0.738 & 0.659 & 0.524 \\
    Step1X-Edit    & 0.847 & 0.761 & 0.741 & 0.461 \\
    
    \arrayrulecolor{gray}\hdashline\arrayrulecolor{black}
    
    \textbf{Ours} & \best{0.853} & \best{0.766} & \best{0.748} & \best{0.454} \\ 
    \hline
  \end{tabular}
  \label{tab:baseline_comparison_styled_v1}
\end{table}

We fine-tune the backbone diffusion model under the proposed Multi-Turn Image Editing Framework using our multi-turn editing dataset. Each training sample consists of an initial source image and a sequence of reference image--instruction pairs.

During training, we explicitly unroll the editing process across $K$ turns. At the $k$-th turn, the model takes the edited result from the previous turn as the new source image, together with the current reference images and instruction, and produces a new edited result. We apply supervision at each turn by minimizing the diffusion reconstruction loss between the model prediction and the ground-truth edited result:
\begin{equation}
\mathcal{L}_{\text{edit}} = \sum_{k=1}^{K} \mathcal{L}_{\text{diff}}\!\left( \hat{\mathbf{I}}_k, \mathbf{I}_k^{\ast} \right),
\end{equation}
where $\hat{\mathbf{I}}_k$ and $\mathbf{I}_k^{\ast}$ denote the predicted and ground-truth results at the $k$-th turn, respectively.

In practice, independently supervising each turn may cause cross-turn instability, such as background drift or global appearance inconsistency. To mitigate this, we introduce a regularization term that encourages consistency between the predicted noise directions of adjacent turns:
\begin{equation}
\mathcal{L}_{\text{reg}} = \sum_{k=2}^{K} \left\| \hat{\boldsymbol{\epsilon}}_k - \hat{\boldsymbol{\epsilon}}_{k-1} \right\|_2^2,
\end{equation}
which penalizes large denoising-direction deviations across successive turns.

\begin{table}[ht]
  \centering
  \caption{Quantitative results on our dataset for multi-image input and multi-turn editing. \textbf{Boldface} represents best results.}
  \small
  \renewcommand\arraystretch{1.2} 
  \setlength{\tabcolsep}{2.6mm}
  
  \begin{tabular}{l|cccc}
    \hline
    \multirow{2}{*}{\textbf{Method}} & \multicolumn{4}{c}{\textbf{Metrics}} \\ 
    \cline{2-5}                           
    & CLIP-I$\uparrow$ & Clip-T$\uparrow$ & DINO$\uparrow$ & LPIPS$\downarrow$ \\
    \hline
    
    VINCIE      & 0.729 & 0.638 & 0.491 & 0.671 \\
    DreamOmni2  & 0.841 & 0.745 & 0.703 & 0.453 \\
    OmniGen2    & 0.782 & 0.702 & 0.573 & 0.604 \\
    Qwen-2509        & 0.803 & 0.683 & 0.622 & 0.504 \\
    
    \arrayrulecolor{gray}\hdashline\arrayrulecolor{black}
    
    \textbf{Ours} & \best{0.894} & \best{0.762} & \best{0.798} & \best{0.332} \\ 
    \hline
  \end{tabular}
  \label{tab:baseline_comparison_styled_v2}
\end{table}

The final training objective combines the editing loss and the regularization term:
\begin{equation}
\mathcal{L} = \mathcal{L}_{\text{edit}} + \lambda_{\text{reg}} \, \mathcal{L}_{\text{reg}},
\end{equation}
where $\lambda_{\text{reg}}$ controls the strength of the regularization.

\section{Experiments}
To evaluate our proposed framework for consistent multi-image input multi-turn editing, we conduct comprehensive experiments on both multi-turn and multi-image input editing tasks. We compare against state-of-the-art baselines, employ a suite of quantitative and qualitative metrics, and utilize our custom dataset alongside established benchmarks for fair assessment.

\subsection{Experimental Setup}
\textbf{Baseline.}
For multi-image input and multi-turn editing, we compare with OmniGen2~\cite{wu2025omnigen2}, DreamOmni2~\cite{xia2025dreamomni2}, Qwen-2509~\cite{wu2025qwen}, and VINCIE~\cite{qu2025vincie}.
\textbf{Evaluation Datasets.}
For single-image multi-turn editing, we evaluate all methods on Pico-Banana-400K~\cite{qian2026pico}. We randomly sample 300 trajectories from its multi-turn subset and retain their original sequential structure for evaluation.
For multi-image input and multi-turn editing, we use our constructed dataset and hold out 15\% of the trajectories for testing. 
\textbf{Metrics.}
We evaluate edited images using CLIP-I for visual similarity between outputs and the ground-truth images, CLIP-T~\cite{radford2021learning,lu2026fademem} for semantic alignment between outputs and the corresponding descriptions, DINO similarity\cite{caron2021emerging} for robust subject identity preservation, and LPIPS for perceptual distance to ground truth.

\begin{figure*}[htbp]  
\centering  
\includegraphics[width=\textwidth]{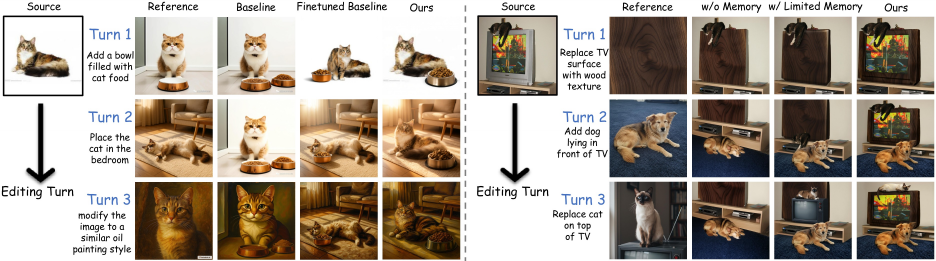}
\caption{Ablation study of the multi-turn framework and cross-turn memory mechanism. Our full method maintains coherent editing and subject consistency across turns.}
\label{fig:abla1}
\end{figure*}

\subsection{Implementation Details}
Our framework is implemented in PyTorch using the DiffSynth-Studio codebase, and is built upon Qwen-Image-Edit-2509~\cite{wu2025qwen}, which we extend with custom long-context disentanglement and a cross-turn visual memory mechanism.
We train our model on the proposed multi-turn multi-image editing dataset, where each trajectory contains 3 to 10 sequential editing steps. Unless otherwise specified, training and evaluation are conducted within a 10-turn setting, since increasing the number of editing turns brings diminishing returns beyond 10 turns. The model is fine-tuned using AdamW with a learning rate of $1e^{-5}$ and adopts mixed-precision training. Training is conducted on 64 A6000 GPUs and takes approximately 100 hours.

\subsection{Qualitative Comparisons}


\textbf{Single-image Multi-turn.}
Figure~\ref{fig:Single-image Multi-turn} compares single-image multi-turn
editing over three turns. In the zoom-in and style-transfer example,
MTC-Edit introduces identity shifts, while Step1X-Edit and Bagel
lose facial details. In the example involving global appearance changes
and object removal, baselines exhibit semantic drift, incomplete removal,
or background inconsistencies. Our method follows instructions while
preserving subject identity and scene structure.

\textbf{Multi-image input and Multi-turn.}
Figure~\ref{fig:Multi-image Multi-turn} shows multi-turn editing with
different reference images at each turn. In the cat example, baselines
often overwrite earlier edits, changing the scene or misaligning the
glasses. In the truck example, some baselines shift objects or lose details
introduced in earlier turns. Our method integrates new references while
preserving previous edits.


\subsection{Quantitative Comparisons}

\textbf{Single-image Multi-turn.}
Table~\ref{tab:baseline_comparison_styled_v1} reports quantitative results on single-image multi-turn editing. Our method achieves the best performance across all metrics, demonstrating stronger visual fidelity, instruction alignment, and long-term consistency. Compared with Bagel and MTC-Edit, the gains in CLIP-I and DINO indicate better preservation of identity and structure as edits accumulate. Although Step1X-Edit is competitive, it still lags behind our method, especially on LPIPS, suggesting fewer accumulated artifacts.




\textbf{Multi-image input and Multi-turn.}
Table~\ref{tab:baseline_comparison_styled_v2} presents results on the more challenging multi-image multi-turn setting. Compared with VINCIE, OmniGen2, Qwen-2509, and DreamOmni2, our method performs best across all metrics. The improvements in CLIP-I and DINO indicate stronger object identity and scene-structure preservation, while the gains in CLIP-T and LPIPS suggest better instruction following and reduced visual drift. These results show the benefit of explicitly modeling cross-turn visual context for stable multi-image multi-turn editing.

\subsection{Ablation Study}
We conduct ablation studies to evaluate the Multi-Turn Image Editing Framework and the Cross-Turn Visual Memory Mechanism. 
Quantitative results are reported in Table~\ref{tab:ablation_study_transposed}, with representative qualitative examples shown in Figure~\ref{fig:abla1}.

\begin{table}[htbp]
  \centering
  \caption{Quantitative comparison of ablation experiments. \textbf{Boldface} represents the best results.}
  \small
  \renewcommand\arraystretch{1.2} 
  \setlength{\tabcolsep}{1.8mm} 
  
  \begin{tabular}{l|cccc}
    \hline
    \multirow{2}{*}{\textbf{Method}} & \multicolumn{4}{c}{\textbf{Metrics}} \\
    \cline{2-5}
    & CLIP-I$\uparrow$ & Clip-T$\uparrow$ & DINO$\uparrow$ & LPIPS$\downarrow$ \\
    \hline
    
    Baseline & 0.803 & 0.683 & 0.622 & 0.504 \\
    w/o Framework  & 0.869 & 0.750 & 0.745 & 0.394 \\
    w/o Memory  & 0.872 & 0.751 & 0.753 & 0.383 \\
    w/ Limited Memory & 0.877 & 0.759 & 0.756 & 0.380 \\
    
    \arrayrulecolor{gray}\hdashline\arrayrulecolor{black}
    
    \textbf{Ours} & \best{0.894} & \best{0.762} & \best{0.798} & \best{0.332} \\ 
    \hline
  \end{tabular}
  \label{tab:ablation_study_transposed}
\end{table}



\textbf{Ablation on the Multi-Turn Image Editing Framework.}
To verify the necessity of explicit multi-turn modeling, we remove the multi-turn framework and train the model on decomposed single-turn editing pairs. As shown in Table~\ref{tab:ablation_study_transposed}, this variant performs worse than the full model across all metrics, indicating degraded structural consistency and perceptual stability. The qualitative results in Figure~\ref{fig:abla1} further show progressive quality degradation and identity drift.

\textbf{Ablation on the Cross-Turn Visual Memory Mechanism.}
Without cross-turn memory, the model relies only on the immediate previous output, leading to error accumulation and identity drift. We also consider a fixed-length memory buffer (``w/ Limited Memory''), which improves short-term consistency over the no-memory variant but still tends to forget early-turn information. In contrast, our full model achieves the best performance across all metrics, demonstrating stronger long-term structural and perceptual consistency. As shown in Figure~\ref{fig:abla1}, the full memory mechanism better preserves previously introduced attributes and supports reliable accumulation of edits across multiple turns.

\section{Conclusion}
We presented a unified framework for multi-image input and multi-turn image editing, enabling effective iterative editing with multiple reference images. To support long-horizon interactions, we further introduce a Cross-Turn Visual Memory Mechanism that adaptively retrieves relevant visual and textual context across editing steps. Together with a dedicated multi-turn dataset for progressive supervision, our method achieves strong and stable performance. Notably, it generalizes to varying numbers of reference images and extended editing horizons while preserving subject identity and compositional consistency. Extensive experiments validate the effectiveness of our approach.

\bibliography{aaai2027}

\end{document}